\documentclass[letterpaper, 10 pt, conference]{cdcconf}  

\IEEEoverridecommandlockouts                              
\usepackage{eso-pic}            

\usepackage{amsmath}
\usepackage{amssymb}
\usepackage{amsfonts}           
\usepackage{bm}                 
\usepackage{mathrsfs}           
\usepackage{siunitx}            
\usepackage{textcomp}           

\usepackage{graphicx}           
\usepackage{epstopdf}           
\usepackage{subcaption}         
\usepackage{picinpar}           
\usepackage{mwe}                
\usepackage{graphicx}

\usepackage{xcolor}             

\usepackage{array}              
\usepackage{booktabs}           
\usepackage{multirow}           
\usepackage{multicol}           
\usepackage{makecell}           
\usepackage{adjustbox}          
\usepackage{pbox}               

\usepackage{enumerate}          

\usepackage{algorithm}          
\usepackage{algpseudocode}
\usepackage{amsmath,amssymb,mathtools}

\usepackage{amsthm}
\theoremstyle{definition}
\newtheorem{assumption}{Assumption}
\newtheorem{proposition}{Proposition}
\newtheorem{remark}{Remark}

\usepackage{float}              
\usepackage{stfloats}           

\usepackage{alltt}              
\usepackage{verbatim}           
\usepackage{comment}            
\usepackage{cite}	

\usepackage{rotating}           
\usepackage{flushend}           
\usepackage{nomencl}            
\usepackage{lipsum}

\title{\LARGE \bf
CABO: Complexity-Aware Bayesian Optimization for Data-Driven Controller Structure Selection
}

\author{Hoyeong Yeo$^{1}$, Taejune Kong$^{1}$, Kwanghyun Cho$^{2}$, and Sehoon Oh$^{1}$
\thanks{
 	* This work was supported by the National Research Foundation of Korea(NRF) grants funded by the Korea government(MSIT) (RS-2024-00354028, RS-2026-25481357), and the Strategy Technology Development Programs of the Ministry of Trade, Industry \& Energy of KOREA(RS-2024-00432390). (Sehoon Oh is the corresponding author.)
}
\thanks{$^{1}$Hoyeong Yeo, Taejune Kong, and Sehoon Oh are with the Department of Robotics and Mechatronics
Engineering, DGIST, Daegu 42988, Korea.
        {\tt\small {\{hoyeong23, hanulktj, sehoon\}}@dgist.ac.kr}}%
\thanks{$^{2}$ Kwanghyun Cho is with the Department of Electrical Engineering, Pusan National University, Busan, 46241, Korea.
        {\tt\small khcho@pusan.ac.kr}}%
}

\begin{document}

\AddToShipoutPictureBG*{%
  \AtPageLowerLeft{%
    \raisebox{0.35cm}{\makebox[\paperwidth]{%
      \parbox[b]{0.85\paperwidth}{\centering\scriptsize
        Accepted to the 65th IEEE Conference on Decision and Control (CDC 2026).
        DOI: to be added.\\[2pt]
        \copyright~2026 IEEE. Personal use of this material is permitted. Permission from IEEE
        must be obtained for all other uses, in any current or future media, including
        reprinting/republishing this material for advertising or promotional purposes,
        creating new collective works, for resale or redistribution to servers or lists,
        or reuse of any copyrighted component of this work in other works.}}}}}

\maketitle
\thispagestyle{empty}
\pagestyle{empty}

\begin{abstract}

The performance of iterative learning control (ILC) with basis functions strongly depends on the selection of the feedforward model structure. In particular, the choice of model order introduces a trade-off between tracking accuracy and numerical conditioning. Underparameterized models lack expressiveness, while overparameterized models lead to ill-conditioning and unstable learning. This paper proposes a data-driven approach for automatic model order selection in basis function ILC using Bayesian optimization (BO). The model order is treated as a discrete design variable, and a complexity-aware cost function is introduced to balance tracking performance and numerical robustness. The proposed method, referred to as complexity-aware BO (CABO), integrates
ILC for parameter optimization and BO for structure selection, enabling efficient exploration of the discrete model space. Simulation results on a two-mass system demonstrate that CABO successfully identifies an appropriate model structure, improves
tracking performance, and remains stable at noise levels where overparameterized models diverge. The results highlight the  effectiveness of combining data-driven learning with probabilistic optimization for structure selection in ILC.

\end{abstract}

\section{INTRODUCTION}

Iterative Learning Control (ILC) has been extensively studied as a data-driven approach to iteratively refine feedforward (FF) inputs for repetitive tasks\cite{bristow2006survey}. By leveraging data from previous trials, ILC can achieve high tracking performance without requiring an accurate system model. However, conventional ILC learns a task-specific input signal, which limits its ability to generalize to varying reference trajectories\cite{moore1993iterative}. To address this limitation, basis function ILC (B-ILC) has been proposed, where the FF controller is parameterized using predefined basis functions, enabling improved task flexibility and generalization \cite{van2010using,bolder2014rational,van2015iterative}.

Despite these advantages, the performance of B-ILC critically depends on the choice of the basis function structure \cite{van2010using,bolder2014rational}. In particular, the order of the rational basis functions determines the complexity of the FF controller and directly affects its ability to approximate the inverse system dynamics. If the model order is too low, the FF controller lacks sufficient degrees of freedom to capture important system characteristics such as resonances and anti-resonances, resulting in poor tracking performance. On the other hand, if the model order is too high, the resulting overparameterization introduces redundancy\cite{ljung1999system}, which can lead to ill-conditioning in the regression problem and degrade the convergence of ILC\cite{pillonetto2022regularized}.

Several approaches have been proposed to address the basis function selection problem. In particular, sparse optimization techniques such as least absolute shrinkage and selection operator (LASSO) \cite{tibshirani1996regression} and least angle regression and shrinkage (LARS) \cite{efron2004least} have been applied to automatically select relevant basis functions from an overparameterized candidate set \cite{ickenroth2025automatic,ickenroth2025learning}, though at the cost of indirect, regularization-based structure selection and careful hyperparameter tuning to balance sparsity and performance.

An alternative perspective is to directly formulate the model order selection problem as a discrete optimization problem. In the context of rational FF controllers, the numerator and denominator orders naturally lie in a discrete (integer-valued) space. However, optimizing such discrete design variables is challenging, especially when the objective function is only available through expensive experiments. Bayesian optimization (BO), based on Gaussian process (GP) models, has emerged as an effective framework for optimizing black-box functions that are expensive to evaluate and lack analytical expressions \cite{berkenkamp2016safe, neumann2019data, konig2025adaptive}. Importantly, recent studies have shown that BO can be extended to handle integer-valued variables by properly modeling the discrete nature of the search space, leading to improved optimization performance compared to naive approaches \cite{beckers2019closed, garrido2020dealing}.

Motivated by these observations, this paper proposes a data-driven approach to automatically determine the optimal basis function order in B-ILC using BO. The key idea is to treat the model order as a discrete design variable and optimize it directly based on experimental performance. In addition, when tuning controllers using BO, requirements beyond raw performance can be imposed either as explicit safety constraints, known as safe BO (SafeOpt) \cite{berkenkamp2023bayesian, cole2024safe}, or through a barrier-based reformulation \cite{wang2025optimal}. Rather than encoding such requirements as constraints, we embed the complexity requirement directly into the objective through a complexity-aware cost function that penalizes both insufficient model complexity (leading to poor tracking) and excessive complexity (leading to ill-conditioning). This enables the proposed method to efficiently identify a model structure that balances performance and robustness.

The main contributions of this paper are as follows:
\begin{enumerate}
    \item A complexity-aware cost function is proposed to address both underparameterization and overparameterization issues in B-ILC.
    \item By integrating the proposed cost function with BO, the structure of basis functions in B-ILC can be automatically optimized while explicitly accounting for model complexity.
    \item The proposed framework enables automatic identification of an appropriate model structure, leading to improved tracking performance and robust learning behavior, as demonstrated through numerical simulations.
\end{enumerate}


This paper is organized as follows. Section II formulates the optimal order selection problem. Section III analyzes how overparameterization induces ill-conditioning of the ILC regressor. Section IV introduces the proposed complexity-aware BO (CABO) framework for automatic order selection. Section V validates the proposed method through several simulations. Finally, Section VI summarizes the findings and future work.

\subsection{Notation}

To facilitate understanding of the mathematical expressions used in this paper, we introduce the following notation. The 2-norm of a vector $x$ is defined as $||x||_2=\sqrt{x^\top x}$, and its squared form is written as $||x||_2^2=x^\top x$.

Bold lowercase symbols (e.g., $\mathbf{u}, \mathbf{y}$) denote finite-length signal vectors, while bold uppercase symbols (e.g., $\mathbf{G}$) denote matrices in lifted form. Scalar signals at time index $t$ are denoted by $u[t]$ and $y[t]$. In this paper, a discrete-time, linear time-invariant (LTI), single-input single-output (SISO) system is considered. The input and output signals are represented as vectors $\mathbf{u}, \mathbf{y} \in \mathbb{R}^N$, where $N \in \mathbb{N}$ denotes the signal length.

The system is represented in lifted form using a convolution matrix $\mathbf{G} \in \mathbb{R}^{N \times N}$, which is constructed from the impulse response coefficients $g(t), \; t \in \mathbb{Z}_{\ge 0}$. The input-output relationship can then be written as
\begin{equation}
    \scalebox{0.8}{$
    \underbrace{\begin{bmatrix}y[0] \\ y[1] \\ \vdots \\ y[N-1] \end{bmatrix}}_{\mathbf{y}} = 
    \underbrace{\begin{bmatrix}g(0) & 0 & \cdots & 0 \\
    g(1) & g(0) & \cdots & 0  \\
    \vdots & \vdots & \ddots & \vdots \\
    g(N-1) & g(N-2) & \cdots & g(0)\end{bmatrix}}_{\mathbf{G}}
    \underbrace{\begin{bmatrix}u[0] \\ u[1] \\ \vdots \\ u[N-1]\end{bmatrix}}_{\mathbf{u}}$} \notag
\end{equation}

\section{Optimal Order Selection Problem}

In this section, we formulate the problem of selecting an appropriate model order for the FF controller in B-ILC.

\subsection{Control Setup and System Description}

\begin{figure}[t]
    \centering
    \includegraphics[width=0.8\linewidth]{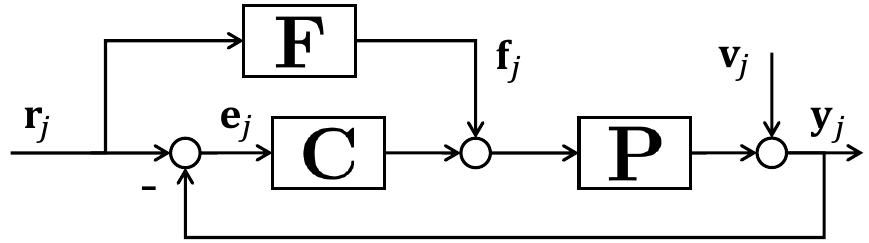}
    \caption{Block diagram of the $j\text{th}$ closed-loop system with FF controller $\mathbf{F}$.}
    \label{fig:closed_loop_scheme}
    \vspace{-0.2in}
\end{figure}

Consider a discrete-time, SISO, LTI system represented in lifted form as shown in Fig.~\ref{fig:closed_loop_scheme}. The actual plant, FF and feedback (FB) controllers are denoted by $\mathbf{P}, \mathbf{F}, \mathbf{C} \in \mathbb{R}^{N \times N}$, respectively. Let $j \in \mathbb{N}$ denote the trial index. 

For each trial, the reference, output, FF input, measurement noise, and tracking error are denoted by $\mathbf{r}_j, \mathbf{y}_j, \mathbf{f}_j, \mathbf{v}_j,$ and $\mathbf{e}_j \in \mathbb{R}^N$, respectively. The lifted error dynamics are given by
\begin{equation}
    \mathbf{e}_j = \mathbf{S} \mathbf{r}_j - \mathbf{J} \mathbf{f}_j - \mathbf{S} \mathbf{v}_j,
\end{equation}
where
\begin{equation}
    \mathbf{S} = (\mathbf{I} + \mathbf{C}\mathbf{P})^{-1}, 
    \quad 
    \mathbf{J} = \mathbf{S}\mathbf{P},
\end{equation}
with the sensitivity matrix $\mathbf{S} \in \mathbb{R}^{N \times N}$, and the process sensitivity matrix $\mathbf{J} \in \mathbb{R}^{N \times N}$.

Neglecting measurement noise for clarity, the ideal FF input that achieves perfect tracking is given by
\begin{equation}
    \mathbf{f}_j = \mathbf{P}^{-1} \mathbf{r}_j.
\end{equation}

Since the exact inverse of the plant is generally unavailable, the FF controller is parameterized and iteratively updated.

\subsection{Basis Function Parameterization and ILC Formulation}\label{sec:basis}

To enable task generalization, the FF controller is parameterized using rational basis functions that accurately capture the dynamic characteristics of the actual plant $\mathbf{P}$:
\begin{equation}
    \mathbf{F}(\theta) = \mathbf{B}^{-1}(\theta)\mathbf{A}(\theta),
\end{equation}
where
\begin{align}
    \mathbf{A}(\theta) = \sum_{i=1}^{n_a} \Omega_i^A\,\theta_i^A, \quad \mathbf{B}(\theta) = \mathbf{I} + \sum_{i=1}^{n_b} \Omega_i^B\,\theta_i^B,
    \label{eq:basis_parameterization}
\end{align}
with the orders of numerator and denominator $n_a, n_b \in \mathbb{Z}_{\ge 0}$, parameter vector $\theta = [(\theta^A)^\top, (\theta^B)^\top]^\top \in \mathbb{R}^{n_a+n_b}$, and predefined lifted basis matrices $\Omega_i^A, \Omega_i^B \in \mathbb{R}^{N \times N}$, taken throughout as powers of a single causal lifted operator, so that $\mathbf{A}(\theta)$ and $\mathbf{B}(\theta)$ are lower-triangular Toeplitz and commute with the other lifted matrices.

The FF input is then given by
\begin{equation}
    \mathbf{f}_j = \mathbf{F}(\theta_j)\, \mathbf{r}_j.
\end{equation}

The goal of norm-optimal ILC is to determine the parameters $\theta_{j+1}$ that minimize a quadratic performance criterion:
\begin{equation}
    \theta_{j+1}^\star = \arg\min_{\theta_{j+1}} V(\theta_{j+1}), \quad V(\theta_{j+1}) = \frac{1}{2}\|\hat{\mathbf{e}}_{j+1}\|_2^2,
    \label{eq:ilc_cost_function}
\end{equation}
where $\hat{\mathbf{e}}_{j+1} = \mathbf{e}_j - \hat{\mathbf{J}} \left(\mathbf{f}_{j+1} - \mathbf{f}_j\right)$ is the predicted error and $\hat{\mathbf{J}} \in \mathbb{R}^{N \times N}$ is an estimated model of $\mathbf{J}$.

The performance of the ILC algorithm strongly depends on the choice of the model orders $n_a$ and $n_b$, which determine the structure of the FF controller.

\subsection{Problem Formulation}
Selecting an appropriate model order is essential for achieving both high tracking performance and stable learning behavior. We formulate the model order selection problem as determining the optimal orders of the FF controller such that the tracking error is minimized while maintaining favorable numerical conditioning of the ILC optimization problem.

This problem involves a discrete search space and performance evaluations that rely on experiments or simulations. Hence, an efficient data-driven optimization approach is required to balance tracking performance and numerical robustness. This motivates the use of BO, which will be introduced in the next section.

\section{Parameterization and Conditioning in B-ILC}

In this section, the parameter optimization procedure of B-ILC is presented using a least-squares (LS) formulation, and the
resulting effect of model order on numerical conditioning is analyzed.

\subsection{Norm-optimal ILC for Parameter Optimization}

For a fixed model order, the FF controller parameters $\theta$ are optimized using norm-optimal ILC. To minimize the cost function in \eqref{eq:ilc_cost_function}, the following first-order optimality condition is considered:
\begin{equation}
    \frac{\partial V(\theta_{j+1})}{\partial \theta_{j+1}}
    = \left(\frac{\partial\hat{\mathbf{e}}_{j+1}}{\partial \theta_{j+1}}\right)^\top \hat{\mathbf{e}}_{j+1} = 0.
    \label{eq:derivative_of_cost_function}
\end{equation}

The predicted error can be rearranged as follows, revealing a LS structure:
\begin{equation}
    \hat{\mathbf{e}}_{j+1}
    = \mathbf{B}^{-1}(\theta_{j+1}) \tilde{\mathbf{e}}_j 
    - \mathbf{B}^{-1}(\theta_{j+1})
    \left[\hat{\mathbf{J}}\mathbf{\Psi}^A_{\mathbf{r}_j}, - \mathbf{\Psi}^B_{\tilde{\mathbf{e}}_j}\right]\theta_{j+1}.
    \label{eq:revised_predicted_error}
\end{equation}

By combining \eqref{eq:derivative_of_cost_function} and \eqref{eq:revised_predicted_error}, the update law for $\theta_{j+1}$ is obtained as
\begin{equation}
    \scalebox{0.9}{$\displaystyle
    \theta_{j+1} =
    \left\{
    \left(\frac{\partial\hat{\mathbf{e}}_{j+1}}{\partial \theta_{j+1}}\right)^\top
    \mathbf{\Phi}(\theta_{j+1})
    \right\}^{-1}
    \left(\frac{\partial\hat{\mathbf{e}}_{j+1}}{\partial \theta_{j+1}}\right)^\top
    \mathbf{B}^{-1}(\theta_{j+1}) \tilde{\mathbf{e}}_j,
    $}
    \label{eq:next_theta}
\end{equation}
where
\begin{subequations}
    \begin{align}
        &\tilde{\mathbf{e}}_{j} = \mathbf{e}_j+\hat{\mathbf{J}}\mathbf{f}_j, \label{eq:e_tilde}\\
        &\frac{\partial\hat{\mathbf{e}}_{j+1}}{\partial \theta_{j+1}} = \mathbf{B}^{-1}(\theta_{j+1})
        \left[
        -\hat{\mathbf{J}}\mathbf{\Psi}^{A}_{\mathbf{r}_j},
        \mathbf{F}(\theta_{j+1})\hat{\mathbf{J}}\mathbf{\Psi}^B_{\mathbf{r}_j}
        \right], \\
        & \mathbf{\Phi}(\theta_{j+1}) = \mathbf{B}^{-1}(\theta_{j+1})
        \left[
        \hat{\mathbf{J}}\mathbf{\Psi}^A_{\mathbf{r}_j},
        - \mathbf{\Psi}^B_{\tilde{\mathbf{e}}_j}
        \right]. \label{eq:regressor_Phi}
    \end{align}
\end{subequations}
Here, $\mathbf{\Phi}(\cdot)$ denotes the ILC regressor, which is composed of the lifted data matrices $\mathbf{\Psi}^A_{(\cdot)}$ and $\mathbf{\Psi}^B_{(\cdot)}$ constructed from the basis functions and signals. For example,
\begin{equation}
    \mathbf{\Psi}^A_{\mathbf{r}_j} =
    \begin{bmatrix}
        \Omega_1^A \mathbf{r}_j & \Omega_2^A \mathbf{r}_j & \cdots & \Omega_{n_a}^A \mathbf{r}_j
    \end{bmatrix},
\end{equation}
and similarly for the other terms.

Factoring $\tilde{\mathbf{e}}_j$ in \eqref{eq:e_tilde} as $\mathbf{B}^{-1}(\theta_j) \big(\mathbf{e}_j + [\,\hat{\mathbf{J}}\mathbf{\Psi}^A_{\mathbf{r}_j},\, \mathbf{\Psi}^B_{\mathbf{e}_j}\,]\theta_j\big)$, the update \eqref{eq:next_theta} takes the affine form
\begin{equation}
    \theta_{j+1} = \mathbf{Q}_j \theta_j + \mathbf{L}_j \mathbf{e}_j,
    \label{eq:ILC_update_rule}
\end{equation}
where
\begin{subequations}
    \begin{align}
        \mathbf{L}_j &= \mathbf{R}_j \mathbf{B}^{-1}(\theta_{j}), 
        \quad \mathbf{Q}_j = \mathbf{L}_j\left[\hat{\mathbf{J}} \mathbf{\Psi}^A_{\mathbf{r}_j}, \mathbf{\Psi}^B_{\mathbf{e}_j}\right], \\
        \mathbf{R}_j &=\left\{\left(\frac{\partial\hat{\mathbf{e}}_{j+1}}{\partial \theta_{j+1}}\right)^\top\mathbf{\Phi}(\theta_{j+1})\right\}^{-1}\left(\frac{\partial\hat{\mathbf{e}}_{j+1}}{\partial \theta_{j+1}}\right)^\top\mathbf{B}^{-1}(\theta_{j+1}).
    \end{align}
\end{subequations}
Due to $\mathbf{B}^{-1}(\theta_{j+1})$, the problem is nonlinear in $\theta_{j+1}$ and generally non-convex, which makes optimization intractable. To address this issue, an iterative LS approach is employed, where $\mathbf{B}^{-1}(\theta_{j+1})$ is approximated using its value from the previous iteration. This results in a sequence of linear LS problems that can be solved efficiently \cite{bolder2014rational}.

\subsection{Overparameterization and Ill-Conditioning}

If the selected basis function order exceeds that of the true system, the model becomes overparameterized and contains parameter directions that have no influence on the FF control action. It is shown below that these redundant directions are exactly those associated with a common polynomial factor, and that they render the regressor \eqref{eq:regressor_Phi} ill-conditioned.

Let the true inverse system be represented by the rational function
\begin{equation}
    \mathbf{F}^\star = \frac{\mathbf{A}^\star}{\mathbf{B}^\star},
    \label{eq:true_inverse_system}
\end{equation}
of orders $n_a^\star$ and $n_b^\star$, where $(\mathbf{A}^\star, \mathbf{B}^\star)$ is coprime. Owing to the commutativity noted in Section~\ref{sec:basis}, the rules of scalar rational calculus apply verbatim below.

\begin{assumption}\label{as:common_factor}
The selected orders exceed the true orders by the same amount, $n_a = n_a^\star + r$ and $n_b = n_b^\star + r$ with $r>0$, and the parameter $\theta$ under consideration attains $\mathbf{F}(\theta) = \mathbf{F}^\star$.
\end{assumption}

Under Assumption~\ref{as:common_factor}, the coprimeness of $(\mathbf{A}^\star,\mathbf{B}^\star)$ forces the numerator and the denominator of the model to share a monic common polynomial factor $\mathbf{O}_r(\theta)$ of degree $r$:
\begin{equation}
    \mathbf{A}(\theta) = \mathbf{A}^\star \mathbf{O}_r(\theta), \quad
    \mathbf{B}(\theta) = \mathbf{B}^\star \mathbf{O}_r(\theta).
    \label{eq:common_factor_form}
\end{equation}

Perturbing only $\mathbf{O}_r$, i.e., $\delta\mathbf{A} = \mathbf{A}^\star\delta\mathbf{O}_r$ and $\delta\mathbf{B} = \mathbf{B}^\star\delta\mathbf{O}_r$, and substituting into \eqref{eq:common_factor_form} and the variation of the transfer function yields the exact identity
\begin{equation}
    \delta \mathbf{F} = \frac{\delta \mathbf{A}\mathbf{B} - \mathbf{A}\delta \mathbf{B}}{\mathbf{B}^2} = 0.
    \label{eq:variation_is_zero}
\end{equation}
Such perturbations therefore leave the FF controller, and hence the closed-loop behavior, completely unchanged.

Let $v_c \in \mathbb{R}^{n_a+n_b}$ denote the parameter-space direction associated with a given $\delta\mathbf{O}_r$; as $\delta\mathbf{O}_r$ ranges over its $r$ degrees of freedom, such directions span an $r$-dimensional subspace that is unobservable
in the input--output behavior. Since $\mathbf{\Phi}$ in \eqref{eq:regressor_Phi} represents the sensitivity of the predicted error with respect to the parameters, these redundant directions lead to
\begin{equation}
    \mathbf{\Phi}(\theta) \, v_c \approx 0 ,
    \label{eq:null_direction}
\end{equation}
which, unlike \eqref{eq:variation_is_zero}, holds only approximately because $\mathbf{\Phi}$ is built from the estimated $\hat{\mathbf{J}}$ and evaluated after a finite number of trials, and with equality when $\hat{\mathbf{J}} = \mathbf{J}$ and $\mathbf{F}(\theta) = \mathbf{F}^\star$. 
\begin{proposition}\label{prop:ill_conditioning}
    Under Assumption~\ref{as:common_factor}, the regressor $\mathbf{\Phi}(\theta)$ in 
    \eqref{eq:regressor_Phi} inherits the $r$-dimensional non-identifiability of 
    $\mathbf{F}(\theta)$ established above, so that the regressor becomes 
    ill-conditioned, i.e.,
    \begin{equation}
        \kappa(\mathbf{\Phi}) = \frac{\sigma_{\max}(\mathbf{\Phi})}{\sigma_{\min}(\mathbf{\Phi})} \gg 1.
        \label{eq:condition_number}
    \end{equation}
\end{proposition}
Such ill-conditioning degrades the numerical stability of the parameter update and may lead to poor convergence or even divergence of ILC. This motivates the use of $\kappa(\mathbf{\Phi})$ as a directly measurable indicator of overparameterization, exploited in the cost function proposed in Section~\ref{sec:cabo}. 
\begin{remark}\label{rem:asymmetric}
    The symmetry in Assumption~\ref{as:common_factor} is imposed only for clarity: if the excess orders differ but both remain nonnegative, $r$ is replaced by $\min(n_a - n_a^\star,\, n_b - n_b^\star)$, which vanishes only if one order is exact.
\end{remark}

\section{Complexity-Aware Bayesian Optimization}
\label{sec:cabo}

In this section, we propose a data-driven framework that combines ILC for parameter optimization with BO for structure selection, to automatically determine the optimal basis function order.

\subsection{Complexity-Aware Cost Function}

While ILC optimizes parameters for a fixed model structure, the selection of the model order remains unresolved. To address this, we define a performance metric that captures both tracking accuracy and numerical robustness.

Let $\mathbf{x} = [n_a, n_b]^\top \in \mathcal{X} \subset \mathbb{Z}^2_{\ge 0}$ denote the model order. For each candidate $\mathbf{x}$, we run the ILC procedure and evaluate the following cost function:
\begin{equation}
    h(\mathbf{x}) = w_1 \| \mathbf{e}_1(\mathbf{x}) \|_2^2 + w_2 \log \kappa(\mathbf{\Phi}_1(\mathbf{x})),
    \label{eq:complexity_aware_cost_function}
\end{equation}
where $\mathbf{\Phi}_1$ denotes the regressor \eqref{eq:regressor_Phi} evaluated at the first trial and $\log$ is the natural logarithm. The first term penalizes poor tracking, which results from insufficient model complexity. The second term penalizes overparameterization, which results in ill-conditioning as discussed in Section III. This cost function enables a principled trade-off between accuracy and numerical stability.


\subsection{Bayesian Optimization for Order Selection}

The objective function $h(\mathbf{x})$ is defined over a discrete (integer-valued) domain and can only be evaluated through closed-loop trials, making it a black-box function. Exhaustive or random exploration of such a function is computationally expensive and inefficient. To address this problem, BO is employed, where a surrogate model of the objective function is constructed based on previously observed data. Let the dataset at iteration $m$ be defined as
\[
\mathcal{D}_m = \{(\mathbf{x}_i, h(\mathbf{x}_i))\}_{i=1}^m,
\]
where $\mathbf{x}_i$ denotes a sampled model order and $h(\mathbf{x}_i)$ is the corresponding experimentally evaluated cost.

Using $\mathcal{D}_m$, a probabilistic surrogate model is constructed using a GP, which assumes a zero prior mean:
\begin{equation}
    h(\mathbf{x}) \sim \mathcal{GP}(\mu(\mathbf{x}), \sigma^2(\mathbf{x})),
    \label{eq:GP_surrogate_model}
\end{equation}
where the posterior mean $\mu(\mathbf{x})$ represents the predicted performance and the posterior variance $\sigma^2(\mathbf{x})$ quantifies the uncertainty of the prediction.

For $l$ unexplored candidates collected in
$\mathbf{X}_* = [\,\mathbf{x}_{*,1}, \dots, \mathbf{x}_{*,l}\,]^\top \in \mathcal{X}^{l}$,
the posterior mean and covariance are given by
\begin{subequations}
    \begin{align}
        \mu(\mathbf{X}_*) &= \mathbf{K}_*^\top \left(\mathbf{K}+\sigma_n^2 \mathbf{I}\right)^{-1}\mathbf{h}, \\
        \Sigma(\mathbf{X}_*) &= \mathbf{K}_{**} - \mathbf{K}_*^\top \left(\mathbf{K}+\sigma_n^2 \mathbf{I}\right)^{-1}\mathbf{K}_*,
    \end{align}
\end{subequations}
where $\mathbf{h}$ is the vector of $h(\mathbf{x}_i)$, and $\sigma_n^2$ denotes the noise variance. $\mathbf{K} \in \mathbb{R}^{m \times m}$ is the kernel matrix between the training data, $\mathbf{K}_* \in \mathbb{R}^{m \times l}$ is between the training data and $\mathbf{X}_*$, and $\mathbf{K}_{**} \in \mathbb{R}^{l \times l}$ is between $\mathbf{X}_*$ and itself\cite{yeo2024multi}.

At each iteration, the hyperparameters of the GP model are updated by maximizing the marginal likelihood using the dataset $\mathcal{D}_m$\cite{williams2006gaussian}. Based on the updated surrogate model, the next candidate is selected by maximizing an acquisition function that balances exploration and exploitation.

In this work, the expected improvement (EI)-plus criterion is adopted:
\begin{equation}
    \alpha_{\mathrm{EI+}}(\mathbf{x}_*) = \mathbb{E}\left[\max\left(h_{\mathrm{best}} - h(\mathbf{x}_*)- \xi, 0\right)\right],
    \label{eq:expected_improvement_equation}
\end{equation}
where $\mathbf{x}_* \in \mathcal{X}$ denotes a candidate, $h_{\mathrm{best}}$ denotes the best observed value in $\mathcal{D}_m$, and $\xi$ is a small positive parameter that encourages exploration\cite{snoek2012practical}.

The next model order is then determined as
\begin{equation}
    \mathbf{x}_{m+1} := \arg\max_{\mathbf{x}_* \in \mathcal{X}} \alpha_{\mathrm{EI+}}(\mathbf{x}_*).
    \label{eq:EI_argmax}
\end{equation}

Since the model order consists of two integer variables $(n_a, n_b)$, the search space is defined over a two-dimensional discrete domain and BO is applied directly therein. Unlike continuous relaxation or rounding-based approaches, this formulation explicitly preserves the discrete nature of the problem, ensuring that all evaluated candidates correspond to valid model structures.

\begin{figure}[t]
    \centering
    \includegraphics[width=0.7\linewidth]{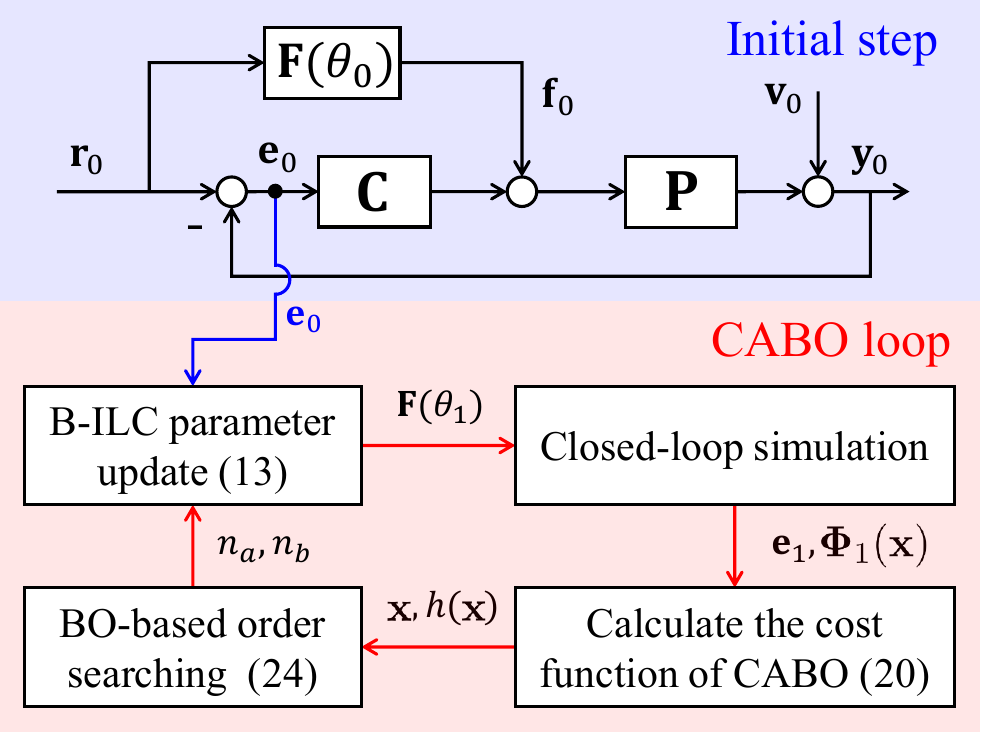}
    \caption{The structure of the proposed complexity-aware BO (CABO) framework for optimal order selection.}
    \label{fig:proposed_method}
    \vspace{-0.1in}
\end{figure}

The overall procedure of CABO is summarized in Fig.~\ref{fig:proposed_method} and Algorithm~\ref{alg:cabo}, where the parameters are reinitialized to $\theta_0$ at every order change so that the observed cost reflects the model structure rather than the parameter history.

\begin{algorithm}
    \caption{CABO-based Optimal Order Selection}
    \begin{algorithmic}[1]
    \Require Randomly initialize the model order $\mathbf{x}_0=(n_{a_0}, n_{b_0})$, the initial parameter $\theta_0$, and the weighting factors $w_1, w_2 \geq 0$ for CABO. Initialize an empty dataset $\mathcal{D} = \emptyset$.
    \State Conduct the first closed-loop trial with the initial FF controller $\mathbf{F}(\theta_0)$ and obtain the initial error $\mathbf{e}_0$.
    \For{$k=1$ \textbf{to} $N_{\mathrm{BO}}$}
        \State Update the FF controller parameters based on the initial error $\mathbf{e}_0$ using \eqref{eq:ILC_update_rule}.
        \State Perform the closed-loop task and compute \eqref{eq:complexity_aware_cost_function}.
        \State Add $(\mathbf{x}_k, h(\mathbf{x}_k))$ to $\mathcal{D}$.
        \State Update \eqref{eq:GP_surrogate_model} based on $\mathcal{D}$, select the optimal order using \eqref{eq:EI_argmax}, and reinitialize the parameter as $\theta_0$.
    \EndFor
    \end{algorithmic}
    \label{alg:cabo}
\end{algorithm}

\section{Simulation Validation}

\begin{figure}[t]
    \centering
    \includegraphics[width=1.0\linewidth]{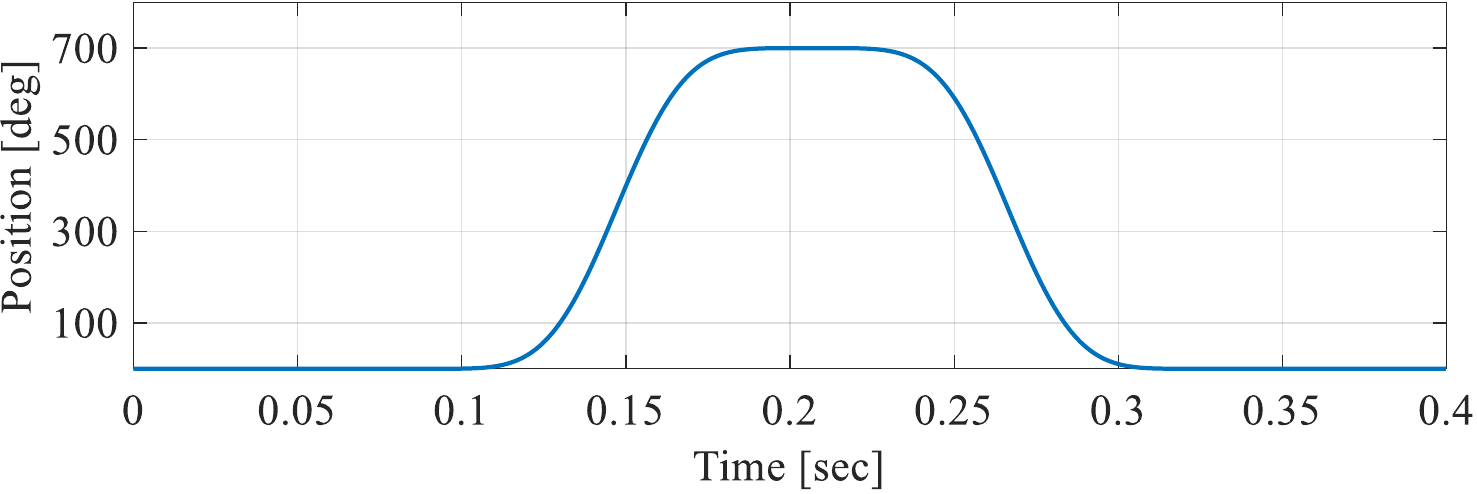}
    \caption{The reference trajectory is generated by integrating a step signal five times, resulting in a smooth trajectory with gradual acceleration and deceleration.}
    \label{fig:exp_reference}
    \vspace{-0.2in}
\end{figure}
In this section, we validate the proposed method by evaluating its ability to automatically select the optimal model order and its impact on ILC performance. The reference trajectory shown in Fig.~\ref{fig:exp_reference} is used throughout the simulations.

\subsection{Simulation Setup}

All simulations are conducted in MATLAB with a sampling time of $T_s = 0.25$ ms. The actual plant $\mathbf{P}$ is modeled as a two-mass system, while the nominal model $\mathbf{P}_n$ captures only rigid-body dynamics. The FB controller $\mathbf{C}$
is designed to stabilize the system.

\begin{align}
    &\mathbf{P}(s) = \frac{4 \times 10^{-4}s^2 + 2 \times 10^{-4}s + 1}{4 \times 10^{-8}s^4 + 10^{-7}s^3 + 5 \times 10^{-4}s^2}, \label{eq:actual_system} \\
    &\mathbf{P}_n(s) = \frac{1}{5 \times 10^{-4}s^2}, \label{eq:nominal_model} \\
    &\mathbf{C}(s) = \frac{63.83s+628.3}{s+628.3}. \label{eq:fb_controller}
\end{align}

To demonstrate that the proposed method can design an appropriate FF controller even with an inaccurate nominal model, $\mathbf{P}_n$ is intentionally chosen as in \eqref{eq:nominal_model}. All models and the controller are discretized using the transformation $s=\left(\frac{1-z^{-1}}{T_s}\right)$.

The basis functions used in ILC are defined as
\begin{subequations}
    \begin{align}
        \Omega^A &= \left[ \left(\frac{1-z^{-1}}{T_s}\right), \dots, \left(\frac{1-z^{-1}}{T_s}\right)^{n_a} \right], \\
        \Omega^B &= \left[ \left(\frac{1-z^{-1}}{T_s}\right), \dots, \left(\frac{1-z^{-1}}{T_s}\right)^{n_b} \right].
    \end{align}
    \label{eq:basis_functions_sim}
\end{subequations}

The initial parameter $\theta_0$ used to initialize the ILC is set independently of the model order, where $\theta_1^A = 10^{-14}$ and all remaining elements are initialized to zero.

For BO, a Mat\'ern 5/2 kernel with automatic relevance determination (ARD) is used, which provides a good balance between smoothness and flexibility for modeling simulation data. The BO search space is defined as $(n_a, n_b) \in [1,6] \times [0,6]$. Since $\mathbf{P}$ is strictly proper, its inverse is improper, so that $n_a \ge n_b$ is required for $\mathbf{F}(\theta)$ to represent the inverse dynamics; candidates violating this condition are excluded from the search domain rather than penalized. Note that the backward-difference parameterization in \eqref{eq:basis_functions_sim} is causal for any $(n_a, n_b)$, so the improper inverse dynamics can be realized without a causality violation.

The weighting factors for CABO in \eqref{eq:complexity_aware_cost_function} are chosen as $w_1=1.5$ and $w_2=0.3$. These values are selected such that the conditioning term becomes decisive only among orders for which the tracking error has saturated; unlike regularization-based selection, both weights act on directly interpretable physical quantities.

To evaluate the effectiveness of CABO in selecting the model structure, three representative cases are considered:
\begin{itemize}
    \item C1: $(n_a, n_b)=(2,0)$, which captures only rigid-body dynamics (underparameterized),
    \item C2: $(n_a, n_b)=(6,3)$, which is selected when only $\| \mathbf{e}_1(\mathbf{x}) \|_2^2$ is considered (overparameterized),
    \item C3: $(n_a, n_b) = (4,2)$, which is selected by the proposed CABO method. This solution is found within only two BO iterations.
\end{itemize}

To further evaluate robustness to noise, we add Gaussian noise to the output using two different standard deviations: $\sigma_m=5\times10^{-3}$ (high noise) and $\sigma_m=10^{-6}$ (low noise).

\subsection{CABO-based Optimal Order Selection}

\begin{figure}[t]
    \centering
    \subfloat[]{\includegraphics[width=0.225\textwidth]{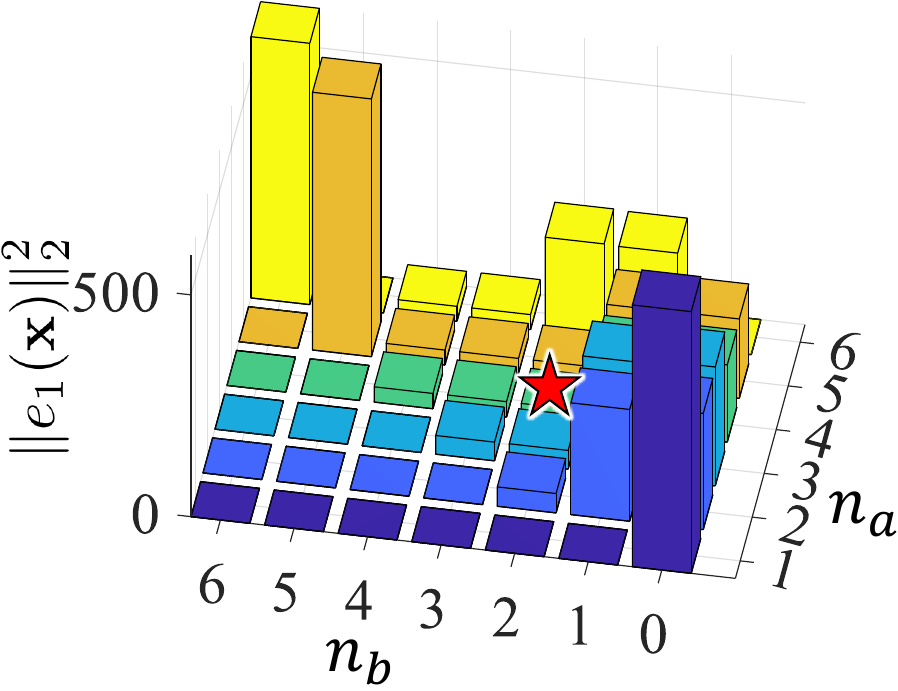}}\hspace{0.1cm}
    \subfloat[]{\includegraphics[width=0.225\textwidth]{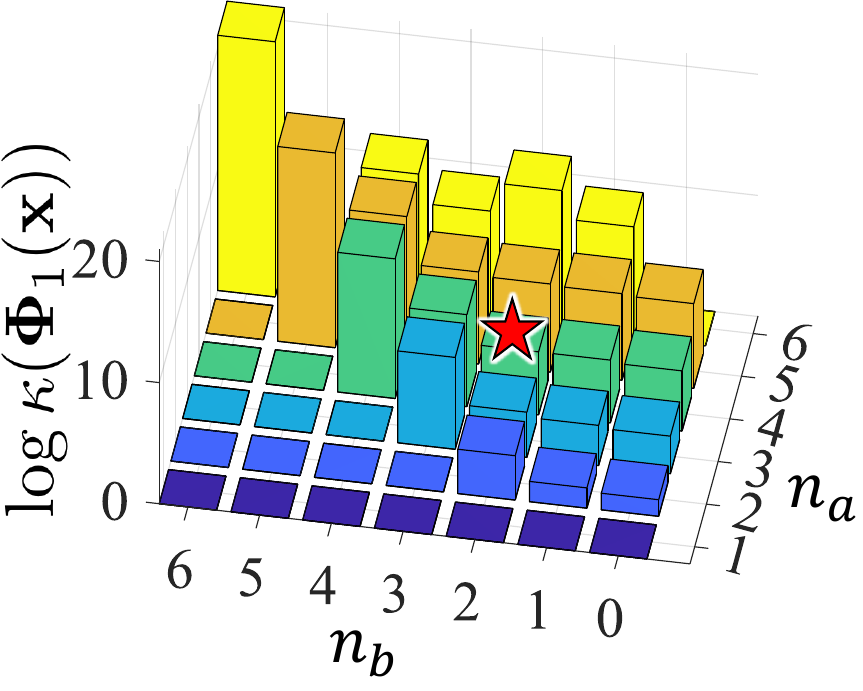}}
    \caption{2-norm of tracking error (a) and logarithm of condition number (b) across different model orders. The optimal order $(n_a, n_b)=(4,2)$ is marked with a red star.}
    \label{fig:two_norm_and_cond_num}
    \vspace{-0.1in}
\end{figure}

Fig.~\ref{fig:two_norm_and_cond_num}(a) shows the 2-norm of the tracking error for different model orders. Larger errors are observed for lower-order models, indicating insufficient model complexity. This prevents BO from selecting overly simple structures. Fig.~\ref{fig:two_norm_and_cond_num}(b) shows the logarithm of the condition number across different model orders. As predicted in Section III, the condition number increases significantly as the model order grows, indicating ill-conditioning due to overparameterization. Note that $\mathbf{P}^{-1}$ in \eqref{eq:actual_system} has numerator and denominator orders $(n_a^\star, n_b^\star) = (4,2)$; CABO recovers exactly this structure, whereas the error-only criterion (C2) overshoots the true orders by $(2,1)$, corresponding to $r=1$ in the sense of Remark~\ref{rem:asymmetric}.

\begin{figure}[t]
    \centering
    \subfloat[]{\includegraphics[height=0.18\textwidth]{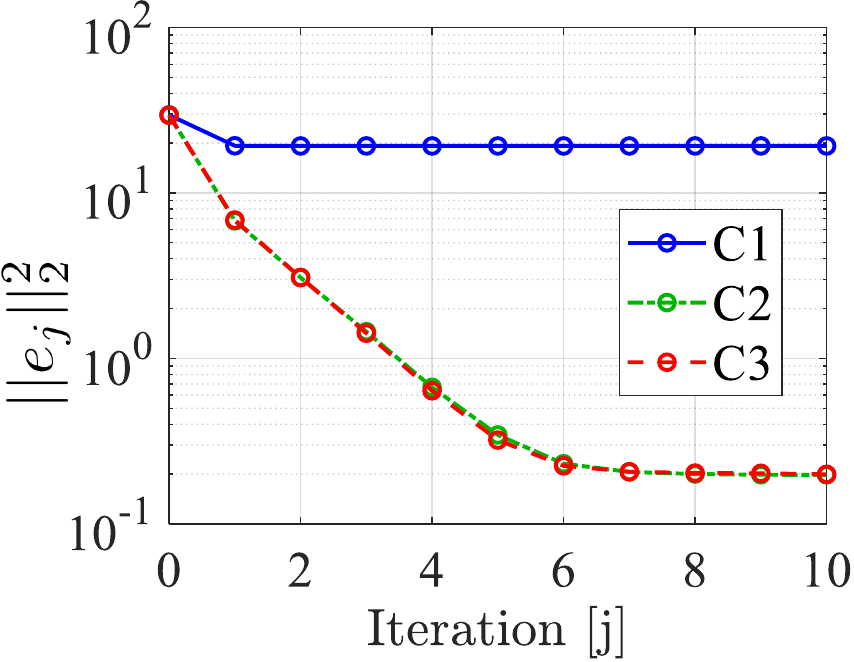}}\hspace{0.3cm}
    \subfloat[]{\includegraphics[height=0.18\textwidth]{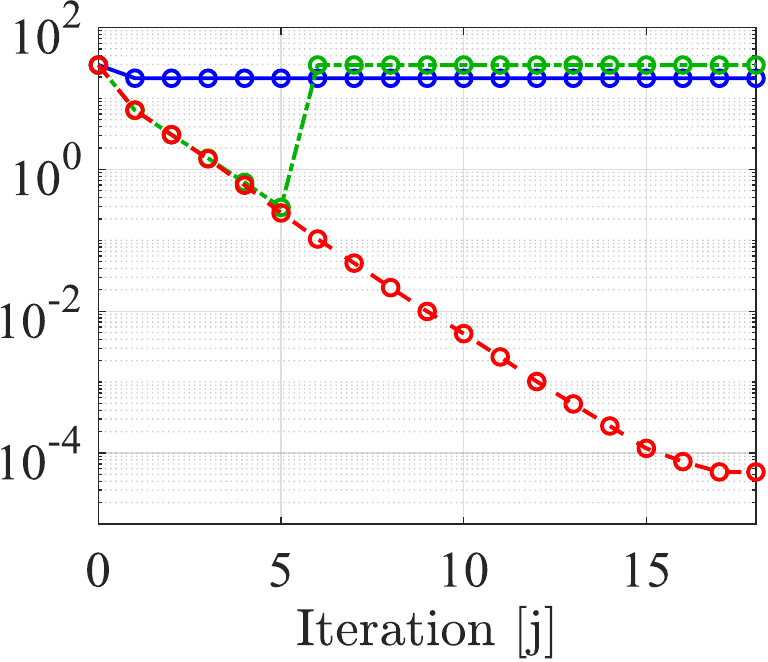}}
    \caption{Effect of noise on learning behavior. $\sigma_m=5\times10^{-3}$ (a), $\sigma_m=10^{-6}$ (b).}
    \label{fig:error_convergence}
    \vspace{-0.2in}
\end{figure}

Fig.~\ref{fig:error_convergence}(a) shows the convergence behavior under high noise. Compared to C1, both C2 and C3 achieve lower tracking errors, indicating that their model orders are sufficiently rich to capture the system dynamics. 

In contrast, Fig.~\ref{fig:error_convergence}(b) shows that when the noise level is low, C2 becomes unstable after several iterations, whereas C1 and C3 remain stable. This is because reduced noise makes the regressor more deterministic: the
redundant directions are no longer excited, so that $\sigma_{\min}(\mathbf{\Phi})$ approaches zero, amplifying the effect of ill-conditioning in overparameterized models.

\begin{figure}[t]
    \centering
    \subfloat[]{\includegraphics[height=0.17\textwidth]{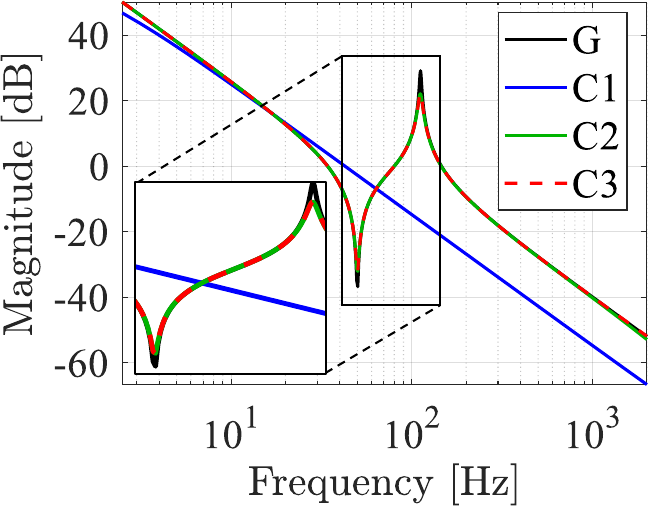}}\hspace{0.1cm}
    \subfloat[]{\includegraphics[height=0.17\textwidth]{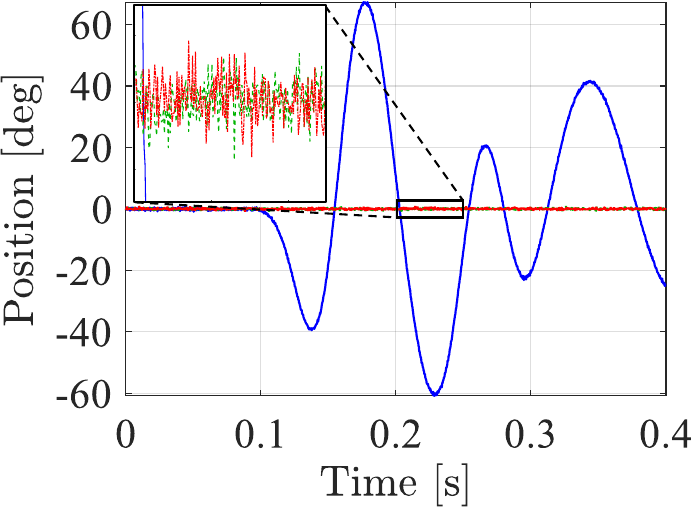}}
    \caption{Comparison of the inverse FF model and the true system in the frequency domain (a) and tracking error in the time domain (b) for $\sigma_m=5\times10^{-3}$.}
    \label{fig:bode_error_comparison}
    \vspace{-0.2in}
\end{figure}

Fig.~\ref{fig:bode_error_comparison}(a) compares the learned inverse FF model with the true system after convergence ($j=10$) under high noise. Unlike C1, which captures only rigid-body dynamics, both C2 and C3 successfully represent important system characteristics such as resonances and anti-resonances. 

Fig.~\ref{fig:bode_error_comparison}(b) shows the tracking error in the time domain using the learned FF controllers. C2 and C3 achieve significantly lower errors, as they better approximate the inverse system dynamics, whereas C1 results in larger errors due to insufficient model complexity. This demonstrates that improved tracking performance is achieved when the FF controller closely matches the inverse dynamics of the system.

\section{Conclusion}

This paper proposed a complexity-aware Bayesian optimization (CABO) framework for automatic model order selection in B-ILC. The proposed approach formulates the order selection problem as a discrete optimization problem and introduces a cost function that balances tracking performance and numerical conditioning.

By integrating ILC-based parameter learning with BO-based structure optimization, the method can efficiently identify an appropriate model complexity directly from measured closed-loop data, without requiring detailed prior knowledge of the system dynamics. Simulation results demonstrated that the proposed method successfully avoids both underparameterization and overparameterization, leading to improved tracking performance and stable learning behavior. 

Future work will extend the proposed framework to multi-input multi-output systems and investigate its application to real-world experimental platforms.



\bibliographystyle{IEEEtran}
\bibliography{cdcconf}

\end{document}